\documentclass{article}

\usepackage[dblblindworkshop, final]{neurips_2026_ML4Mol}

\usepackage[utf8]{inputenc} %
\usepackage[T1]{fontenc}    %
\usepackage{hyperref}       %
\usepackage{url}            %
\usepackage{booktabs}       %
\usepackage{amsfonts}       %
\usepackage{nicefrac}       %
\usepackage{microtype}      %
\usepackage{xcolor}         %
\usepackage{graphicx}
\usepackage{amsmath}
\usepackage{amssymb}
\usepackage{mathtools}
\usepackage{amsthm}
\usepackage{booktabs} 
\usepackage{subcaption}
\usepackage{multirow}
\usepackage{adjustbox}
\usepackage[table]{xcolor}
\usepackage{float}

\workshoptitle{ML4Molecules: Agentic Systems for Molecular Sciences and Representations for the Physical Sciences}
\title{A Hybrid Equivariant–Scalar Message Passing Framework for Geometric Molecular Graphs}

\author{%
  Anna Katharina Picha%
    \\
      Department of Computational Biological Chemistry\\
Faculty of Chemistry \\
  University of Vienna\\
  Vienna 1090, Austria \\
  \texttt{anna.katharina.picha@univie.ac.at} 
  \And
  Stefan Boresch \\
  Department of Computational Biological Chemistry \\
    Faculty of Chemistry \\
  University of Vienna \\
  Vienna 1090, Austria
  \AND
  Nils Morten Kriege \\
  Research Group Data Mining and Machine Learning \\
  Faculty of Computer Science \\
  University of Vienna \\
  Vienna 1090, Austria 
  \And
  Esther Heid \\
  Institute for Materials Chemistry \\
  Faculty of Technical Chemistry \\
  Technical University of Vienna \\
  Vienna 1040, Austria 
}

\begin{document}

\maketitle

\begin{abstract}
Geometric graph neural networks are widely applied to molecular systems, typically relying on local neighborhoods and a common message passing scheme across all distances. However, the distinct physical nature of short-range many-body effects and long-range behavior suggests using separate, distance-dependent representations. We propose a hybrid message passing framework combining equivariant local updates with scalar longer-range interactions. We evaluate the approach on molecular energy and force prediction tasks, analyzing the trade-off between accuracy and computational cost across cutoff configurations. Our results show that combining equivariant and scalar updates can achieve accuracy comparable to fully equivariant models while substantially reducing computational cost.

\end{abstract}

\section{Introduction and Related Work\label{sec:intro}}

Neural networks, and in particular graph neural networks (GNNs), have become a central tool in computational chemistry and physics \cite{Anstine2023,Kaeser2023,Wang_2025}. They are routinely applied to tasks ranging from conformer generation \cite{Liu2022} and chemical property prediction \cite{Zubatyuk2019,Heid_2023} to transition-state \cite{Galustian_2025} and barrier-height prediction \cite{karwounopoulos_heid_2025}, as well as the construction of machine-learned interatomic potentials (MLIPs) for molecular dynamics (MD) simulations \cite{behlerparrinello_2007,tokita_behler_2023}. Since molecular systems are embedded in three-dimensional space, these models often take the form of geometric GNNs, which represent atoms as nodes and their interactions as edges and incorporate spatial information such as interatomic distances and orientations \cite{duval2024hitchhikersguidegeometricgnns}. Through iterative message passing, atom-wise representations are constructed and mapped to molecular properties such as total energies and atomic forces.

MLIPs learn atomic representations and aim to approximate potential energy surfaces that obey fundamental physical symmetries such as \textit{translational}, \textit{permutational}, and \textit{rotational} invariance. These properties ensure that the predicted energy depends only on the intrinsic geometry and composition of the system and not on arbitrary choices of coordinate system or atom ordering. Instead of restricting features to scalars, higher-order geometric features such as scalars, vectors, and higher-order tensors can be used to obtain more expressive atomic representations through equivariant representations \cite{Cohen2016, ThomasSmidth2018, Kondor2018, weiler20183dsteerablecnns, Anderson2019}, see also Section~\ref{sec:physics} in the Appendix. %
Recent MLIPs range from descriptor-based approaches such as ANI \cite{ANI12017,Devereux2020} to geometric and equivariant message passing architectures including SchNet \cite{schnet2017}, PaiNN \cite{painn2021}, DimeNet \cite{gasteiger2022dimenet}, MACE \cite{mace_architecture_2023}, and Equiformer \cite{yi_lun_equiformer_2022,yi_lun_equiformerv2_2023,yi_lun_equiformerv3_2026}.

MLIPs typically rely on a single distance cutoff to define the interaction graph, with interacting atom pairs subsequently processed by the same message passing scheme. %
While long-range effects such as electrostatics and dispersion can be incorporated through explicit corrections or auxiliary mechanisms \cite{fennix23,huguenin_dumittan_2023,Ko2023,kim_universal_2025}, a uniform treatment of interactions across distances remains common.
This practice overlooks an important physical distinction between short- and long-range interactions. At short distances, interactions strongly rely on the specific spatial arrangement of atoms, requiring directional information such as angles and dihedrals. Such information can be captured through triplet-based representations \cite{ANI12017,gasteiger2022dimenet} or explicitly equivariant message passing \cite{painn2021,mace_architecture_2023}, but both introduce additional computational cost compared to purely distance-based scalar representations. In contrast, mid- and long-range interactions, including electrostatics and dispersion, can often be described effectively by pairwise, distance-dependent terms.

Several previous approaches have combined different representations or interaction mechanisms to describe molecular systems. For example, the FENNIX architecture \cite{fennix23} combines local equivariant representations with explicit electrostatic and dispersion energy terms, while SpookyNet \cite{Unke2021} incorporates nonlocal interactions by using a global self-attention mechanism alongside local geometric representations. More recently, FeNNix-Bio1 \cite{Ple2026} introduced a multi-resolution architecture combining short-range geometric representations with physics-inspired longer-range descriptors that account for relative orientations. These studies highlight the potential of combining different representations across interaction ranges. However, while scalar message passing offers computational advantages, it may not fully capture orientation-dependent effects in longer-range interactions. 

In this context, our work investigates the accuracy–computational cost trade-off of combining short-range equivariant message passing with longer-range scalar message passing, without introducing explicit analytical electrostatic or dispersion energy terms. We propose a hybrid message passing scheme by using a hybrid geometric GNN that combines short-range equivariant message passing with computationally cheaper scalar interactions at longer distances. We restrict expressive equivariant message passing to a small local cutoff, while modeling mid-range interactions using scalar message passing based solely on interatomic distances, with a smooth transition between the two regimes.
For this purpose, we propose \texttt{PEANUT} (Predicting Potential Energies with Artificial NeUral neTworks), a simple proof-of-concept GNN architecture using the \texttt{e3nn} package \cite{e3nn, e3nn_software} for the equivariant updates. We evaluate PEANUT on molecular energy and force prediction, varying the short-range cutoff and including or omitting longer-range scalar interactions. Since accurate forces are essential for stable MD simulations, we focus our analysis on force prediction using a subset of the chemically diverse SPICE v2 dataset \cite{Eastman_2024} and the widely used MD17 dataset \cite{md17}. We show that our hybrid approach provides a favorable trade-off between computational efficiency and predictive performance.

\section{Model Architecture}\label{sec:model_architecture}

The central design principle of \texttt{PEANUT} is to separate local geometric and distance-dependent interactions by combining equivariant and scalar message passing at different cutoff radii. We introduce two cutoff radii, $0 \leq r_{\mathit{short}} < r_{\mathit{cut}}$, and corresponding neighborhoods. The short-range neighborhood $\mathcal{N}_{\text{short}}(i)$ comprises neighbors within $r_{\mathit{short}}$, while the larger neighborhood $\mathcal{N}_{\text{long}}(i)$ comprises neighbors within $r_{\mathit{cut}}$. Equivariant interactions are computed over $\mathcal{N}_{\text{short}}(i)$, whereas scalar interactions are computed over $\mathcal{N}_{\text{long}}(i)$. We apply equivariant updates before scalar updates to first construct a geometry-aware local representation, which is subsequently extended using scalar updates over the larger neighborhood. This sequential design may also allow future integration with existing equivariant architectures, whose learned representations could be augmented by an additional scalar message-passing stage. Alternative orderings, including alternating equivariant and scalar updates, are not investigated here.

\subsection{Representation Learning}

An atomistic system consisting of $N$ atoms is described by Cartesian coordinates $\{r_i\}_{i=1}^N$ and atomic species $\{Z_i\}_{i=1}^N$.
Each atom is initially assigned a scalar embedding based on its element type:
\begin{align*}%
h_i^{(0)} = e(Z_i) \in \mathbb{R}^D,
\end{align*}
where $i$ denotes the atom index, $e$ is a learnable embedding lookup table and $D\in\mathbb{N}$ is the embedding dimension. Pairwise distances $r_{ij}$ are encoded as $G$-dimensional radial feature vectors $\phi_{ij} \in \mathbb{R}^G$, which serve as edge-wise embeddings. Further details are provided in Appendix~\ref{sec:representation}.
In the equivariant block, node embeddings $h_i^{(e,t)}$ contain $F_s$ scalar and $F_v$ vector features, corresponding to $F_s+3F_v$ channels. Scalar features are initialized using $h_i^{(0)}$, while vector features are initialized to zero.
For each edge $(i,j)$, radial feature vectors are used to compute learnable weights
$w_{ij} = \mathrm{MLP}(\phi_{ij}) \cdot c_s(r_{ij})$, where $\mathrm{MLP}$ denotes a multilayer perceptron and $c_s$ denotes a smoothing function.
Equivariant messages are computed using the \texttt{FullyConnectedTensorProduct} from \texttt{e3nn}, here denoted as $\text{TP}$, and aggregated over the short-range neighborhood:
\[
h_i^{(e,t+1)} = h_i^{(e,t)} + \sum_{j \in \mathcal{N}_{\text{short}}(i)} \underbrace{\text{TP}\big(h_j^{(e,t)}, Y_{ij};w_{ij}\big)}_{m_{ij}^{(e,t)}},
\]
where $Y_{ij}$ denotes spherical harmonics evaluated on the normalized distance vector $\vec{r}_{ij}/r_{ij}$ up to degree $l_{max}$. The cutoff function $c_s$ that is used to define the pairwise weights $w_{ij}$ smoothly decays to zero at $r_{\mathit{short}}$. To ensure smooth energy and force predictions, all cutoff functions are at least twice continuously differentiable ($\mathcal{C}^2$). %
Details on the construction of the smoothing functions are provided in Section~\ref{smoothing}. The equivariant block is iterated for $N_e$ updates.

The resulting equivariant features are then mapped to a purely scalar representation, 
\[
h_i^{(s,N_e)} = \text{TP}(h_i^{(e,N_e)}, h_i^{(e,N_e)}),
\]
where the \texttt{FullyConnectedTensorProduct} TP produces a scalar output. Scalar message passing is subsequently performed over the full cutoff range: %
\[
h_i^{(s, N_e + t+1)} = h_i^{(s, N_e + t)} + \sum\limits_{j \in\mathcal{N}_{\text{long}}(i)}\underbrace{f_{\mathit{scupdate}}(h_j^{(s, N_e+t)} \,\|\, \phi_{ij})}_{m_{ij}^{(s,N_e + t)}} \,\cdot\, c_l(r_{ij}),
\]
where $f_{\mathit{scupdate}}$ is an MLP and $c_l(r_{ij})$ smoothly decays to zero at $r_{\mathit{cut}}$ (for more details on the smoothing function, see also Section~\ref{smoothing}). This process is repeated for $N_s$ updates. After $T=N_e+N_s$ message passing iterations, atom-wise energy contributions are predicted as $E_i = f_{\mathit{energy}}(h_i^{(s, T)}) \in \mathbb{R}$ and the total potential energy is obtained by summation:
\[
E = \sum_{i=1}^N E_i.
\]
Atomic forces are obtained as the negative gradient of the predicted energy with respect to the atomic positions using automatic differentiation. The training loss is a weighted sum of energy and force losses; details are provided in the Appendix~\ref{sec:loss_function}. The model architecture is illustrated in Figure~\ref{fig:architecture} in Appendix~\ref{sec:architecture_fig}.

\subsection{Smoothing Functions}\label{smoothing}

Since $r_{\mathit{short}}$ is comparatively small, we use a cutoff function that preserves the signal over most of the inner region and decays only near the cutoff $r_{\mathit{short}}$. The key building block is a \emph{quintic} function $q_a^b : [a,b] \rightarrow [0,1]$, as also employed in \cite{unke_meuwly_2019}:
\begin{align*}
q_a^b(x) = 1- 6\left(\frac{x-a}{b-a}\right)^5 + 15\left(\frac{x-a}{b-a}\right)^4 - 10\left(\frac{x-a}{b-a}\right)^3,
\end{align*}
which satisfies
\begin{align}\label{eq:quintic_props}
\begin{array}{rll}
q_a^b(a) &=& 1,\\
q_a^b(b) &=& 0,\\
(q_a^b)'(a) = (q_a^b)'(b) &=& 0,\\
(q_a^b)''(a) = (q_a^b)''(b) &=& 0.
\end{array}
\end{align}

This function is applied to the final part of an interaction sphere to ensure smoothness at the cutoff, while the signal may initially decrease linearly to reduce early scaling. Hence, we additionally define a linear scaling function $l : [0,r_{\mathit{cut}}] \rightarrow [0,1]$:
\[
l(x) = 1 - \frac{x}{2r_{\mathit{cut}}}.
\]

We combine these two functions to define a smoothing function $c(. ; r, B) : [0,\infty) \rightarrow [0,1]$:
\begin{align}\label{eq:smoothin_full}
c(x;r,B) =
\begin{cases}
l(x), & 0 \leq x \le B \cdot r,\\
l(x)\cdot  q_{B \cdot r}^{r}(x), & B \cdot r \le x \le r,\\
0, & x \geq r,
\end{cases}
\end{align}
where $B \in (0,1)$ controls the steepness of the smoothing function as well as the starting point for the quintic smooth scaling. We then define $c_s$ and $c_l$ for the short- and long-range parts, respectively, as $c_s(x) = c(x;r_{\mathit{short}},B)$ and $c_l(x) = c(x;r_{\mathit{cut}},B)$.
The initial linear decay gradually reduces the contributions of more distant neighbors without excessively suppressing interactions within small cutoff radii, while the quintic transition ensures a smooth decay to zero near the cutoff.
The smoothing functions are shown in Figure \ref{fig:smoothing} in Appendix \ref{sec:smoothing}.

\section{Experiments}

To investigate model performance across a chemically diverse set of configurations, we consider a subset of the SPICE v2 dataset \cite{Eastman_2024}, referred to as WPS (water, PubChem, solvated).
The WPS dataset contains systems with 63–110 atoms and covers 10 different atom species. A detailed description of the subset selection and data splits is provided in Appendix~\ref{sec:dataset}. Most contemporary MLIP architectures are evaluated on established benchmark datasets such as QM9 \cite{Ramakrishnan2014} and MD17 \cite{md17}. We do not consider QM9 because it does not provide force labels, which are essential for our analysis. Instead, we evaluate PEANUT on MD17, which provides both energy and force labels and is therefore well suited for assessing the effect of varying the short-range equivariant cutoff on force predictions.

For the WPS dataset, energy MAEs are reported per atom, whereas for MD17, energy MAEs refer to total molecular energies. Force MAEs are averaged over Cartesian force components for both datasets.
As our primary goal is to investigate the interplay between equivariant and scalar message passing and the effect of the equivariant cutoff, we use a fixed set of hyperparameters across all experiments rather than performing extensive task-specific optimization. This allows for a controlled comparison of the different model configurations. The full set of hyperparameters is provided in Table~\ref{tab:hyperparams} in Appendix~\ref{sec:hyp_param}.

\subsection{Baseline}

As baselines, we study the purely equivariant \texttt{PEANUT} model without scalar updates as well as a scalar-only model obtained by setting the inner cutoff $r_{\mathit{short}}$ to zero. We compare these baseline models with the corresponding hybrid \texttt{PEANUT} configurations in terms of both prediction accuracy and inference time. This allows us to investigate the effect of combining equivariant short-range and scalar mid-range interactions and to assess the resulting trade-off between accuracy and computational efficiency. All hybrid configurations share the same architectural hyperparameters and number of trainable parameters. The equivariant-only and scalar-only baselines are obtained by removing the respective message-passing stages, resulting in reduced network depth and parameter counts, as well as differences in the effective interaction range.

\subsection{WPS Set}

The WPS dataset contains diverse molecular and multi-molecular systems. We fix $r_{\mathit{cut}}=8.0$~\AA{} and vary the short-range cutoff $r_{\mathit{short}}$. Three independent 0.8/0.1/0.1 train/validation/test splits are used for each configuration. We report mean and standard deviation of the energy and force MAEs, together with inference time in ms (Figure~\ref{fig:wps_performance} and Table~\ref{tab:wps} in Appendix~\ref{sec:wps_dataset}). Note that, as both energy and force evaluation are highly relevant, inference here corresponds to one forward and backward pass. While energy errors vary only moderately across cutoff configurations, force prediction accuracy improves substantially when introducing a non-zero equivariant cutoff, with further increases providing diminishing improvements. This suggests that force prediction is particularly sensitive to the inclusion of local equivariant representations, making it an informative metric for assessing the proposed accuracy–cost trade-off. Meanwhile, inference time increases substantially with increasing equivariant cutoff. A cutoff around $3.0$~\AA{} therefore provides a favorable compromise between accuracy and computational cost.

The WPS systems contain multiple molecules and interactions can extend beyond the $8$~\AA{} cutoff. As a baseline study, we compare the hybrid model with several equivariant model versions in which scalar updates are disabled (see Figure~\ref{fig:wps_performance}). The equivariant-only model with a $3.5$~\AA{} cutoff is the first to outperform the mixed configuration with a $2.0$~\AA{} equivariant cutoff, but requires substantially higher computational cost. This comparison further supports the benefit of combining scalar and equivariant message passing to achieve a favorable accuracy--efficiency trade-off.

\begin{figure}[H]
    \centering
    \includegraphics[width=1\linewidth]{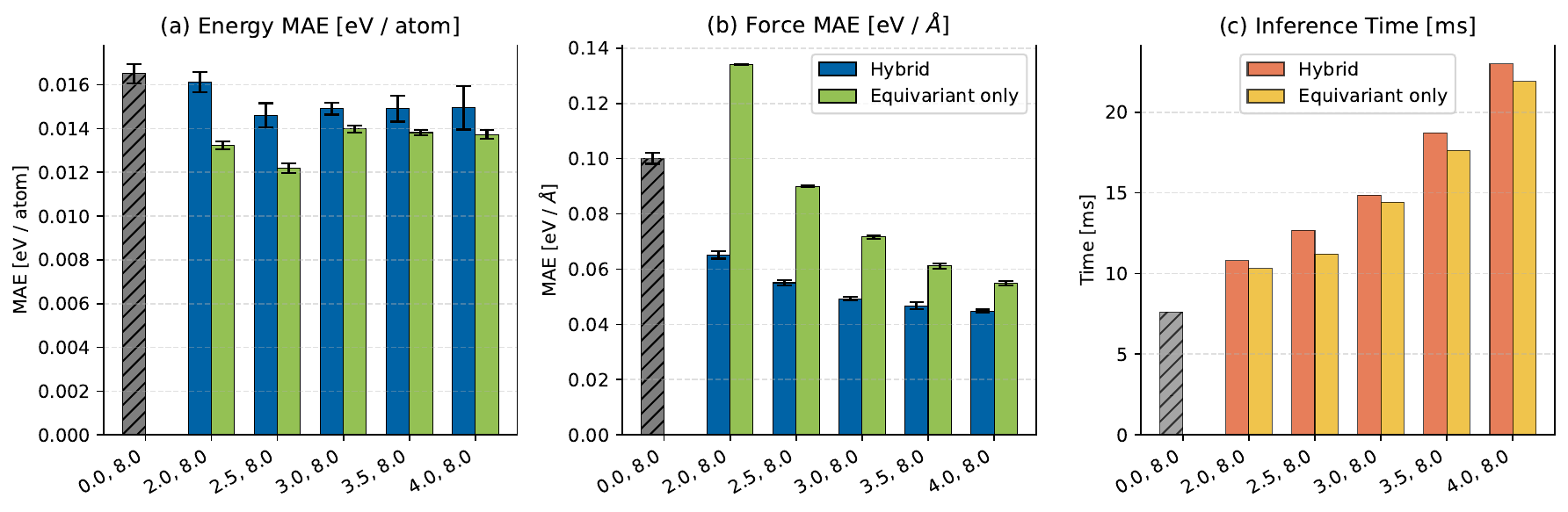}
    \caption{Mean absolute error (MAE) and inference time for different cutoff combinations tested on the WPS dataset. Each pair specifies the cutoffs for the equivariant block (first) and scalar updates (second). The [0.0, 8.0] configuration corresponds to the purely scalar model and is shown in gray. (a) Energy MAE in [eV/atom], (b) force MAE in [eV/\AA], both shown as mean $\pm$ standard deviation, and (c) average inference time in ms, computed as mean over 10,000 model evaluations.}
    \label{fig:wps_performance}
\end{figure}

\subsection{MD17 Set}

The MD17 dataset \cite{md17} consists of structures, energies, and forces from ab initio molecular dynamics simulations of eight small organic molecules (for more details, see Appendix~\ref{sec:md17_data}). For each molecule, we train models with a fixed long-range cutoff of $r_{\mathit{cut}}=8.0$~\AA{} and short-range equivariant cutoffs $r_{\mathit{short}} \in \{0.0,2.0,2.5,3.0\}$~\AA{}. The $[0.0,8.0]$ configuration corresponds to a purely scalar model. For each molecule, we randomly select 1250 structures, using 1000 for training and 125 each for validation and testing. To account for variations due to data selection, we generate three independent splits and report the mean MAE across them. Results are reported in Table~\ref{tab:md17}, with corresponding standard deviations provided in Table~\ref{tab:md17_std} (Appendix~\ref{sec:md17_results}).

The MD17 experiments are intended to assess the influence of the equivariant cutoff on energy and force prediction within the PEANUT architecture, rather than to establish a direct performance ranking against existing MLIPs. For context, we also include published results for SchNet, DimeNet, PaiNN, PhysNet, MACE, and Equiformer \cite{gasteiger2022dimenet,painn2021,mace_architecture_2023,yi_lun_equiformer_2022}. Energy errors are reported as molecular MAEs (kcal/mol), while force errors are reported as MAEs over Cartesian force components (kcal/mol/\AA). Note that the literature values are not directly comparable due to differences in data splits and, in some cases, dataset versions. In particular, MACE was evaluated on the revised MD17 dataset (rMD17 \cite{christensen2020rolegradientsmachinelearning}), whereas our experiments use the original MD17 dataset.

Overall, increasing the equivariant cutoff generally improves force prediction accuracy, although the magnitude of the improvement depends on the molecular system. In particular, introducing even a relatively small equivariant neighborhood substantially reduces force errors compared with the purely scalar configuration. Energy errors also tend to decrease with increasing equivariant cutoff, but show a less consistent dependence. For some molecules, such as benzene, relatively small equivariant cutoffs already yield comparable accuracy to larger cutoffs.

\section{Conclusion, Limitations, and Outlook}

In this work, we introduced a machine-learned interatomic potential that combines equivariant and scalar message passing through a dual-cutoff design. We showed that a short cutoff for equivariant updates combined with a longer cutoff for scalar interactions achieves accuracy comparable to models relying exclusively on equivariant updates over larger neighborhoods, while substantially reducing computational cost. This design is motivated by the idea that local geometric information can be captured through equivariant representations, while computationally cheaper scalar representations may be sufficient to describe additional interactions over larger neighborhoods. These results suggest that this separation of interaction regimes provides a promising route toward more computationally efficient machine-learned potentials while maintaining competitive predictive accuracy.

It should be noted that the use of a fixed global cutoff restricts the explicit treatment of interactions beyond this distance, and no hyperparameter tuning was performed, meaning that the reported results may not reflect the full potential of the architecture. Future work could systematically explore cutoff radii, including element-dependent inner cutoffs, to further optimize the balance between accuracy and efficiency.  Training with optimized hyperparameters on larger and more diverse datasets, including evaluations on chemically distinct test systems, would enable a more comprehensive assessment of the model's generalization and transferability. Furthermore, while the baseline comparisons provide insight into the performance of the individual and combined message-passing approaches, differences in model capacity may also contribute to the observed results. A more comprehensive ablation study, controlling for network depth and parameter count, would therefore help to better isolate the contributions of the different message-passing stages. Finally, as our approach may also serve as an extension to existing MLIP architectures, we plan to investigate whether the hybrid message-passing and dual-cutoff approach can be applied to state-of-the-art equivariant models, such as MACE, to assess its general applicability and potential computational benefits. Evaluating the computational benefits in full molecular dynamics simulations remains an important direction for future work.

{
\small

\bibliography{peanut_2026}

@Article{Heid_2023,
  author    = {Heid, Esther and Greenman, Kevin P. and Chung, Yunsie and Li, Shih-Cheng and Graff, David E. and Vermeire, Florence H. and Wu, Haoyang and Green, William H. and McGill, Charles J.},
  title     = {Chemprop: A Machine Learning Package for Chemical Property Prediction},
  journal   = {Journal of Chemical Information and Modeling},
  year      = {2023},
  volume    = {64},
  number    = {1},
  pages     = {9--17},
  month     = dec,
  issn      = {1549-960X},
  doi       = {10.1021/acs.jcim.3c01250},
  publisher = {American Chemical Society (ACS)},
}

@Article{Wang_2025,
  author    = {Wang, Yuanqing and Takaba, Kenichiro and Chen, Michael S. and Wieder, Marcus and Xu, Yuzhi and Zhu, Tong and Zhang, John Z. H. and Nagle, Arnav and Yu, Kuang and Wang, Xinyan and Cole, Daniel J. and Rackers, Joshua A. and Cho, Kyunghyun and Greener, Joe G. and Eastman, Peter and Martiniani, Stefano and Tuckerman, Mark E.},
  title     = {On the design space between molecular mechanics and machine learning force fields},
  journal   = {Applied Physics Reviews},
  year      = {2025},
  volume    = {12},
  number    = {2},
  month     = apr,
  issn      = {1931-9401},
  doi       = {10.1063/5.0237876},
  publisher = {AIP Publishing},
pages = {021304},
}

@Article{Kaeser2023,
  author    = {Käser, Silvan and Vazquez-Salazar, Luis Itza and Meuwly, Markus and Töpfer, Kai},
  journal   = {Digital Discovery},
  title     = {Neural network potentials for chemistry: concepts, applications and prospects},
  year      = {2023},
  issn      = {2635-098X},
  number    = {1},
  pages     = {28--58},
  volume    = {2},
  doi       = {10.1039/d2dd00102k},
  publisher = {Royal Society of Chemistry (RSC)},
}

@misc{mace_architecture_2023,
      title={MACE: Higher Order Equivariant Message Passing Neural Networks for Fast and Accurate Force Fields}, 
      author={Ilyes Batatia and Dávid Péter Kovács and Gregor N. C. Simm and Christoph Ortner and Gábor Csányi},
      year={2023},
      eprint={2206.07697},
      archivePrefix={arXiv},
      primaryClass={stat.ML},
      url={https://arxiv.org/abs/2206.07697}, 
}

@misc{painn2021,
      title={Equivariant message passing for the prediction of tensorial properties and molecular spectra}, 
      author={Kristof T. Schütt and Oliver T. Unke and Michael Gastegger},
      year={2021},
      eprint={2102.03150},
      archivePrefix={arXiv},
      primaryClass={cs.LG},
      url={https://arxiv.org/abs/2102.03150}, 
}

@article{schnet2017,
      title={SchNet: A continuous-filter convolutional neural network for modeling quantum interactions}, 
      author={Kristof T. Schütt and Pieter-Jan Kindermans and Huziel E. Sauceda and Stefan Chmiela and Alexandre Tkatchenko and Klaus-Robert Müller},
      year={2017},
      eprint={1706.08566},
      archivePrefix={arXiv},
      primaryClass={stat.ML},
      url={https://arxiv.org/abs/1706.08566}, 
    journal={arXiv}
}

@Article{Devereux2020,
	author    = {Christian Devereux and Justin S. Smith and Kate K. Huddleston and Kipton Barros and Roman Zubatyuk and Olexandr Isayev and Adrian E. Roitberg},
	journal   = {J. Chem. Theory Comput.},
	title     = {Extending the Applicability of the {ANI} Deep Learning Molecular Potential to Sulfur and Halogens},
	year      = {2020},
	month     = {jun},
	number    = {7},
	pages     = {4192--4202},
	volume    = {16},
	doi       = {10.1021/acs.jctc.0c00121},
	publisher = {American Chemical Society ({ACS})},
}

@Article{ANI12017,
author ="Smith, J. S. and Isayev, O. and Roitberg, A. E.",
title  ="ANI-1: an extensible neural network potential with DFT accuracy at force field computational cost",
journal  ="Chem. Sci.",
year  ="2017",
volume  ="8",
issue  ="4",
pages  ="3192-3203",
publisher  ="The Royal Society of Chemistry",
doi  ="10.1039/C6SC05720A",
url  ="http://dx.doi.org/10.1039/C6SC05720A",
}

@article{spiceeastman2023,
author = {Eastman, Peter and Behara, Pavan and Dotson, David and Galvelis, Raimondas and Herr, John and Horton, Josh and Mao, Yuezhi and Chodera, John and Pritchard, Benjamin and Wang, Yuanqing and Fabritiis, Gianni and Markland, Thomas},
year = {2023},
month = {01},
pages = {},
title = {SPICE, A Dataset of Drug-like Molecules and Peptides for Training Machine Learning Potentials},
volume = {10},
journal = {Scientific Data},
doi = {10.1038/s41597-022-01882-6}
}

@Article{Eastman_2024,
  author    = {Eastman, Peter and Pritchard, Benjamin P. and Chodera, John D. and Markland, Thomas E.},
  title     = {Nutmeg and SPICE: Models and Data for Biomolecular Machine Learning},
  journal   = {Journal of Chemical Theory and Computation},
  year      = {2024},
  volume    = {20},
  number    = {19},
  pages     = {8583--8593},
  month     = sep,
  issn      = {1549-9626},
  doi       = {10.1021/acs.jctc.4c00794},
  publisher = {American Chemical Society (ACS)},
}

@Article{Anstine2023,
	author    = {Dylan M. Anstine and Olexandr Isayev},
	journal   = {J. Phys. Chem. A},
	title     = {Machine Learning Interatomic Potentials and Long-Range Physics},
	year      = {2023},
	month     = {feb},
	number    = {11},
	pages     = {2417--2431},
	volume    = {127},
	doi       = {10.1021/acs.jpca.2c06778},
	publisher = {American Chemical Society ({ACS})},
}

@misc{gasteiger2022dimenet,
      title={Directional Message Passing for Molecular Graphs}, 
      author={Johannes Gasteiger and Janek Groß and Stephan Günnemann},
      year={2022},
      eprint={2003.03123},
      archivePrefix={arXiv},
      primaryClass={cs.LG},
      url={https://arxiv.org/abs/2003.03123}, 
}

@article{behlerparrinello_2007,
  title = {Generalized Neural-Network Representation of High-Dimensional Potential-Energy Surfaces},
  author = {Behler, J\"org and Parrinello, Michele},
  journal = {Phys. Rev. Lett.},
  volume = {98},
  issue = {14},
  pages = {146401},
  numpages = {4},
  year = {2007},
  month = {Apr},
  publisher = {American Physical Society},
  doi = {10.1103/PhysRevLett.98.146401},
  url = {https://link.aps.org/doi/10.1103/PhysRevLett.98.146401}
}

@article{Liu2022,
author = {Liu, Zhen and Zubatiuk, Tetiana and Roitberg, Adrian and Isayev, Olexandr},
title = {Auto3D: Automatic Generation of the Low-Energy 3D Structures with ANI Neural Network Potentials},
journal = {Journal of Chemical Information and Modeling},
volume = {62},
number = {22},
pages = {5373-5382},
year = {2022},
doi = {10.1021/acs.jcim.2c00817},
    note ={PMID: 36112860},
URL = { 
    
        https://doi.org/10.1021/acs.jcim.2c00817
    
},

}

@article{Zubatyuk2019,
author = {Roman Zubatyuk  and Justin S. Smith  and Jerzy Leszczynski  and Olexandr Isayev },
title = {Accurate and transferable multitask prediction of chemical properties with an atoms-in-molecules neural network},
journal = {Science Advances},
volume = {5},
number = {8},
pages = {eaav6490},
year = {2019},
doi = {10.1126/sciadv.aav6490},
URL = {https://www.science.org/doi/abs/10.1126/sciadv.aav6490},
eprint = {https://www.science.org/doi/pdf/10.1126/sciadv.aav6490}}

@misc{duval2024hitchhikersguidegeometricgnns,
      title={A Hitchhiker's Guide to Geometric GNNs for 3D Atomic Systems}, 
      author={Alexandre Duval and Simon V. Mathis and Chaitanya K. Joshi and Victor Schmidt and Santiago Miret and Fragkiskos D. Malliaros and Taco Cohen and Pietro Liò and Yoshua Bengio and Michael Bronstein},
      year={2024},
      eprint={2312.07511},
      archivePrefix={arXiv},
      primaryClass={cs.LG},
      url={https://arxiv.org/abs/2312.07511}, 
}

@Article{Ko2023,
  author    = {Ko, Tsz Wai and Finkler, Jonas A. and Goedecker, Stefan and Behler, Jörg},
  journal   = {Journal of Chemical Theory and Computation},
  title     = {Accurate Fourth-Generation Machine Learning Potentials by Electrostatic Embedding},
  year      = {2023},
  issn      = {1549-9626},
  month     = jun,
  number    = {12},
  pages     = {3567--3579},
  volume    = {19},
  doi       = {10.1021/acs.jctc.2c01146},
  publisher = {American Chemical Society (ACS)},
}

@article{tokita_behler_2023,
    author = {Tokita, Alea Miako and Behler, Jörg},
    title = {How to train a neural network potential},
    journal = {The Journal of Chemical Physics},
    volume = {159},
    number = {12},
    pages = {121501},
    year = {2023},
    month = {09},
    issn = {0021-9606},
    doi = {10.1063/5.0160326},
    url = {https://doi.org/10.1063/5.0160326},
    eprint = {https://pubs.aip.org/aip/jcp/article-pdf/doi/10.1063/5.0160326/19848401/121501_1_5.0160326.pdf},
}

@Article{karwounopoulos_heid_2025,
author ="Karwounopoulos, Johannes and De Landsheere, Jasper and Galustian, Leonard and Jechtl, Tobias and Heid, Esther",
title  ="Graph-based prediction of reaction barrier heights with on-the-fly prediction of transition states",
journal  ="Digital Discovery",
year  ="2025",
volume  ="4",
issue  ="11",
pages  ="3208-3216",
publisher  ="RSC",
doi  ="10.1039/D5DD00240K",
url  ="http://dx.doi.org/10.1039/D5DD00240K"}

@article{huguenin_dumittan_2023,
author = {Huguenin-Dumittan, Kevin K. and Loche, Philip and Haoran, Ni and Ceriotti, Michele},
title = {Physics-Inspired Equivariant Descriptors of Nonbonded Interactions},
journal = {The Journal of Physical Chemistry Letters},
volume = {14},
number = {43},
pages = {9612-9618},
year = {2023},
doi = {10.1021/acs.jpclett.3c02375},
    note ={PMID: 37862712},
URL = {https://doi.org/10.1021/acs.jpclett.3c02375},
}

@article{unke_meuwly_2019,
author = {Unke, Oliver T. and Meuwly, Markus},
title = {PhysNet: A Neural Network for Predicting Energies, Forces, Dipole Moments, and Partial Charges},
journal = {Journal of Chemical Theory and Computation},
volume = {15},
number = {6},
pages = {3678-3693},
year = {2019},
doi = {10.1021/acs.jctc.9b00181},
    note ={PMID: 31042390},
URL = {https://doi.org/10.1021/acs.jctc.9b00181},
}

@misc{ThomasSmidth2018,
    title={Tensor field networks: Rotation- and translation-equivariant neural networks for 3D point clouds}, 
    author={Nathaniel Thomas and Tess Smidt and Steven Kearnes and Lusann Yang and Li Li and Kai Kohlhoff and Patrick Riley},
    year={2018},
    eprint={1802.08219},
    archivePrefix={arXiv},
    primaryClass={cs.LG},
    url={https://arxiv.org/abs/1802.08219}
}

@inproceedings{Anderson2019,
 author = {Anderson, Brandon and Hy, Truong Son and Kondor, Risi},
 booktitle = {Advances in Neural Information Processing Systems},
 editor = {H. Wallach and H. Larochelle and A. Beygelzimer and F. d\textquotesingle Alch\'{e}-Buc and E. Fox and R. Garnett},
 pages = {},
 publisher = {Curran Associates, Inc.},
 title = {Cormorant: Covariant Molecular Neural Networks},
 url = {https://proceedings.neurips.cc/paper_files/paper/2019/file/03573b32b2746e6e8ca98b9123f2249b-Paper.pdf},
 volume = {32},
 year = {2019}
}

@article{Cohen2016,
  author       = {Taco S. Cohen and
                  Max Welling},
  title        = {Steerable CNNs},
  journal      = {CoRR},
  volume       = {abs/1612.08498},
  year         = {2016},
  url          = {http://arxiv.org/abs/1612.08498},
  eprinttype   = {arXiv},
  eprint       = {1612.08498},
  bibsource    = {dblp computer science bibliography, https://dblp.org}
}

@misc{weiler20183dsteerablecnns,
    title={3D Steerable CNNs: Learning Rotationally Equivariant Features in Volumetric Data}, 
    author={Maurice Weiler and Mario Geiger and Max Welling and Wouter Boomsma and Taco Cohen},
    year={2018},
    eprint={1807.02547},
    archivePrefix={arXiv},
    primaryClass={cs.LG},
    url={https://arxiv.org/abs/1807.02547}
}

@misc{Kondor2018,
    title={Clebsch-Gordan Nets: a Fully Fourier Space Spherical Convolutional Neural Network}, 
    author={Risi Kondor and Zhen Lin and Shubhendu Trivedi},
    year={2018},
    eprint={1806.09231},
    archivePrefix={arXiv},
    primaryClass={stat.ML},
    url={https://arxiv.org/abs/1806.09231}
}

@misc{e3nn,
    doi = {10.48550/ARXIV.2207.09453},
    url = {https://arxiv.org/abs/2207.09453},
    author = {Geiger, Mario and Smidt, Tess},
    title = {e3nn: Euclidean Neural Networks},
    publisher = {arXiv},
    year = {2022},
    copyright = {Creative Commons Attribution 4.0 International}
}

@misc{e3nn_software,
    author = {Mario Geiger and
              Tess Smidt and
              Alby M. and
              Benjamin Kurt Miller and
              Wouter Boomsma and
              Bradley Dice and
              Kostiantyn Lapchevskyi and
              Maurice Weiler and
              Michał Tyszkiewicz and
              Simon Batzner and
              Dylan Madisetti and
              Martin Uhrin and
              Jes Frellsen and
              Nuri Jung and
              Sophia Sanborn and
              Mingjian Wen and
              Josh Rackers and
              Marcel Rød and
              Michael Bailey},
    title = {Euclidean neural networks: e3nn},
    month = apr,
    year = 2022,
    publisher = {Zenodo},
    version = {0.5.0},
    doi = {10.5281/zenodo.6459381},
    url = {https://doi.org/10.5281/zenodo.6459381}
}

@article{md17,
author = {Stefan Chmiela  and Alexandre Tkatchenko  and Huziel E. Sauceda  and Igor Poltavsky  and Kristof T. Schütt  and Klaus-Robert Müller },
title = {Machine learning of accurate energy-conserving molecular force fields},
journal = {Science Advances},
volume = {3},
number = {5},
pages = {e1603015},
year = {2017},
doi = {10.1126/sciadv.1603015},
URL = {https://www.science.org/doi/abs/10.1126/sciadv.1603015},
eprint = {https://www.science.org/doi/pdf/10.1126/sciadv.1603015},
}

@Article{Ramakrishnan2014,
  author    = {Ramakrishnan, Raghunathan and Dral, Pavlo O. and Rupp, Matthias and von Lilienfeld, O. Anatole},
  journal   = {Scientific Data},
  title     = {Quantum chemistry structures and properties of 134 kilo molecules},
  year      = {2014},
  issn      = {2052-4463},
  month     = aug,
  number    = {1},
  volume    = {1},
  doi       = {10.1038/sdata.2014.22},
  publisher = {Springer Science and Business Media LLC},
}

@Article{Perdew1996,
  author    = {Perdew, John P. and Burke, Kieron and Ernzerhof, Matthias},
  journal   = {Physical Review Letters},
  title     = {Generalized Gradient Approximation Made Simple},
  year      = {1996},
  issn      = {1079-7114},
  month     = oct,
  number    = {18},
  pages     = {3865--3868},
  volume    = {77},
  doi       = {10.1103/physrevlett.77.3865},
  publisher = {American Physical Society (APS)},
}

@Article{Tkatchenko2009,
  author    = {Tkatchenko, Alexandre and Scheffler, Matthias},
  journal   = {Physical Review Letters},
  title     = {Accurate Molecular Van Der Waals Interactions from Ground-State Electron Density and Free-Atom Reference Data},
  year      = {2009},
  issn      = {1079-7114},
  month     = feb,
  number    = {7},
  pages     = {073005},
  volume    = {102},
  doi       = {10.1103/physrevlett.102.073005},
  publisher = {American Physical Society (APS)},
}

@article{fennix23,
	title = {{FENNIX}: force-field-enhanced neural network interactions: from local equivariant embedding to atom-in-molecule properties and long-range effects},
	volume = {14},
	url = {http://dx.doi.org/10.1039/D3SC02581K},
	doi = {10.1039/D3SC02581K},
	number = {44},
	journal = {Chem. Sci.},
	author = {Plé, Thomas and Lagardère, Louis and Piquemal, Jean-Philip},
	year = {2023},
	pages = {12554--12569},
}

@Article{Ple2026,
  author    = {Plé, Thomas and Adjoua, Olivier and El Khoury, Léa and Alferkh, Lina and Jing, Zhifeng and Villot, Corentin and Benali, Anouar and Posenitskiy, Evgeny and Lagardère, Louis and Piquemal, Jean-Philip},
  title     = {A Foundation Model for Accurate Atomistic Simulations in Drug Design},
  journal   = {ChemRxiv},
  year      = {2026},
  month     = jul,
  doi       = {10.26434/chemrxiv-2025-f1hgn/v5},
  publisher = {American Chemical Society (ACS)},
}

@Article{Unke2021,
  author    = {Unke, Oliver T. and Chmiela, Stefan and Gastegger, Michael and Schütt, Kristof T. and Sauceda, Huziel E. and Müller, Klaus-Robert},
  journal   = {Nature Communications},
  title     = {SpookyNet: Learning force fields with electronic degrees of freedom and nonlocal effects},
  year      = {2021},
  issn      = {2041-1723},
  month     = Dec,
  number    = {1},
  volume    = {12},
  doi       = {10.1038/s41467-021-27504-0},
  publisher = {Springer Science and Business Media LLC},
}

@misc{christensen2020rolegradientsmachinelearning,
      title={On the role of gradients for machine learning of molecular energies and forces}, 
      author={Anders S. Christensen and O. Anatole von Lilienfeld},
      year={2020},
      eprint={2007.09593},
      archivePrefix={arXiv},
      primaryClass={physics.chem-ph},
      url={https://arxiv.org/abs/2007.09593}, 
}

@Article{Galustian_2025,
  author    = {Galustian, Leonard and Mark, Konstantin and Karwounopoulos, Johannes and Kovar, Maximilian P.-P. and Heid, Esther},
  title     = {GoFlow: efficient transition state geometry prediction with flow matching and E(3)-equivariant neural networks},
  journal   = {Digital Discovery},
  year      = {2025},
  volume    = {4},
  number    = {12},
  pages     = {3492--3501},
  issn      = {2635-098X},
  doi       = {10.1039/d5dd00283d},
  publisher = {Royal Society of Chemistry (RSC)},
}

@Article{kim_universal_2025,
  author    = {Kim, Dongjin and Wang, Xiaoyu and Vargas, Santiago and Zhong, Peichen and King, Daniel S. and Inizan, Theo Jaffrelot and Cheng, Bingqing},
  title     = {A {Universal} {Augmentation} {Framework} for {Long}-{Range} {Electrostatics} in {Machine} {Learning} {Interatomic} {Potentials}},
  doi       = {10.1021/acs.jctc.5c01400},
  issn      = {1549-9618, 1549-9626},
  language  = {en},
  number    = {24},
  pages     = {12709--12724},
  urldate   = {2026-02-02},
  volume    = {21},
  copyright = {https://doi.org/10.15223/policy-029},
  fjournal  = {Journal of Chemical Theory and Computation},
  journal   = {J. Chem. Theory Comput.},
  month     = dec,
  year      = {2025},
}

@Misc{yi_lun_equiformer_2022,
  author    = {Liao, Yi-Lun and Smidt, Tess},
  title     = {Equiformer: Equivariant Graph Attention Transformer for 3D Atomistic Graphs},
  year      = {2022},
  copyright = {Creative Commons Attribution 4.0 International},
  doi       = {10.48550/ARXIV.2206.11990},
  publisher = {arXiv},
}

@Misc{yi_lun_equiformerv2_2023,
  author    = {Liao, Yi-Lun and Wood, Brandon and Das, Abhishek and Smidt, Tess},
  title     = {EquiformerV2: Improved Equivariant Transformer for Scaling to Higher-Degree Representations},
  year      = {2023},
  copyright = {Creative Commons Attribution 4.0 International},
  doi       = {10.48550/ARXIV.2306.12059},
  publisher = {arXiv},
}

@Misc{yi_lun_equiformerv3_2026,
  author    = {Liao, Yi-Lun and Hoffman, Alexander J. and Shen, Sabrina C. and Duval, Alexandre and Norwood, Sam Walton and Smidt, Tess},
  title     = {EquiformerV3: Scaling Efficient, Expressive, and General SE(3)-Equivariant Graph Attention Transformers},
  year      = {2026},
  copyright = {Creative Commons Attribution 4.0 International},
  doi       = {10.48550/ARXIV.2604.09130},
  publisher = {arXiv},
}
\bibliographystyle{unsrt}

}

\appendix

\section{Desired Physical Properties}\label{sec:physics}

\subsection{Invariance} 

Machine-learned interatomic potentials aim to approximate potential energy surfaces that obey fundamental physical symmetries. Independently of the specific model architecture, several invariance properties are therefore desirable for atomistic energy prediction models. The predicted total energy is a function of the Cartesian coordinates and atomic species, i.e. $E = E(\{r_i, Z_i\}_{i=1}^N)$, and should ideally satisfy the following invariances:

\begin{itemize}
\item \textit{Translational invariance}:%
\begin{align}
E(\{r_i + t\}) = E(\{r_i \}), \quad \forall t \in \mathbb{R}^3,
\end{align}

\item \textit{Permutation invariance}:%
\begin{align}
E(\{r_{\pi(i)}, Z_{\pi(i)}\}) = E(\{r_{i}, Z_{i}\}), \quad \forall\text{ permutations } \pi,
\end{align}

\item \textit{Rotational invariance}:%
\begin{align}\label{eq:rotational_invariance}
E(R(\{r_{i}\})) = E(\{r_{i}\}), \quad \forall R \in SO(3).
\end{align}
\end{itemize}

These properties ensure that the predicted energy depends only on the intrinsic geometry and composition of the system and not on arbitrary choices of coordinate system or atom ordering. 

\subsection{Equivariance}

To obtain more expressive representations of atomic environments, many modern architectures incorporate equivariant message passing. A function $f$ is said to be equivariant with respect to rotations if
\[
f(Rx) = R f(x),
\]
for any rotation matrix $R \in SO(3)$. This property is particularly important for vector-valued quantities such as interatomic forces, as it ensures that predictions transform consistently under rotations (and reflections) of the input geometry. In machine-learned interatomic potentials, equivariance is commonly achieved by constructing representations that transform according to irreducible representations of the rotation group. Instead of restricting features to scalars, higher-order geometric features transforming as scalars, vectors, and higher-order tensors can be used to obtain more expressive atomic representations \cite{Cohen2016, ThomasSmidth2018, Kondor2018, weiler20183dsteerablecnns, Anderson2019}.

In this work, equivariant operations are implemented using the \texttt{e3nn} framework \cite{e3nn, e3nn_software}, which provides the necessary building blocks for equivariant neural networks based on spherical harmonics and Clebsch--Gordan coefficients. In particular, we employ the \texttt{FullyConnectedTensorProduct} available in \texttt{e3nn}, which combines features using learnable weights while preserving equivariance. %

\section{Model Details and Training}\label{sec:training_model_details}

\subsection{Distance Representation -- Gauss Functions}\label{sec:representation}

\begin{figure}[H]
    \centering
    \includegraphics[width=1\linewidth]{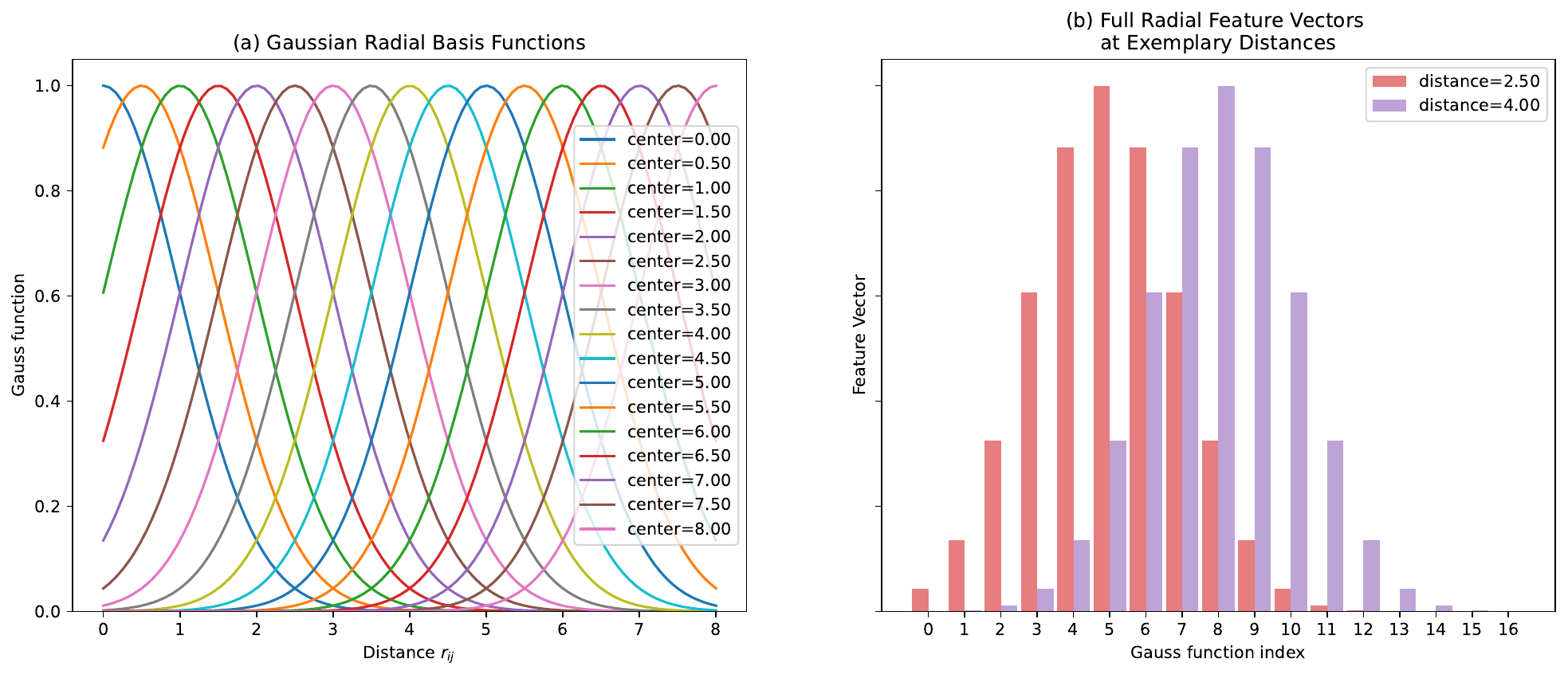}
    \caption{Gaussian Radial Basis functions with $G=17$. Subplot (a) shows Gaussian functions $f_k(r_{ij}), k = 1, \dots, G$ with equidistant centers and with parameter $\eta_k=1$, for all $k$, subplot (b) shows full exemplary radial feature vectors for two different pairwise atom distances.}%
    \label{fig:gauss_functions}
\end{figure}

We use a set of Gauss functions $f_k$ to encode pairwise interatomic distances $r_{ij}$:

\[
f_k(r_{ij}) = e^{-\eta_k(r_{ij}-\psi_k)^2}, \quad k=1,\dots, G,
\]
where $\eta_k$ and $\psi_k$ denote the widths and centers of the Gaussians, respectively. These functions are then used to construct one radial feature vector $\phi_{ij}$ per atom-pair $(i, j)$, projecting the pairwise distance $r_{ij}$ to the full range $[0, r_{\mathit{cut}}]$:
\[
\phi_{ij} = (f_1(r_{ij}), f_2(r_{ij}), \dots, f_G(r_{ij}))^T \in \mathbb{R}^G.
\]
Figure \ref{fig:gauss_functions} shows representative plots for (a) Gauss functions and (b) two example radial feature vectors.

\subsection{Smoothing Functions}\label{sec:smoothing}

\begin{figure}[H]
    \centering
    \includegraphics[width=0.7\linewidth]{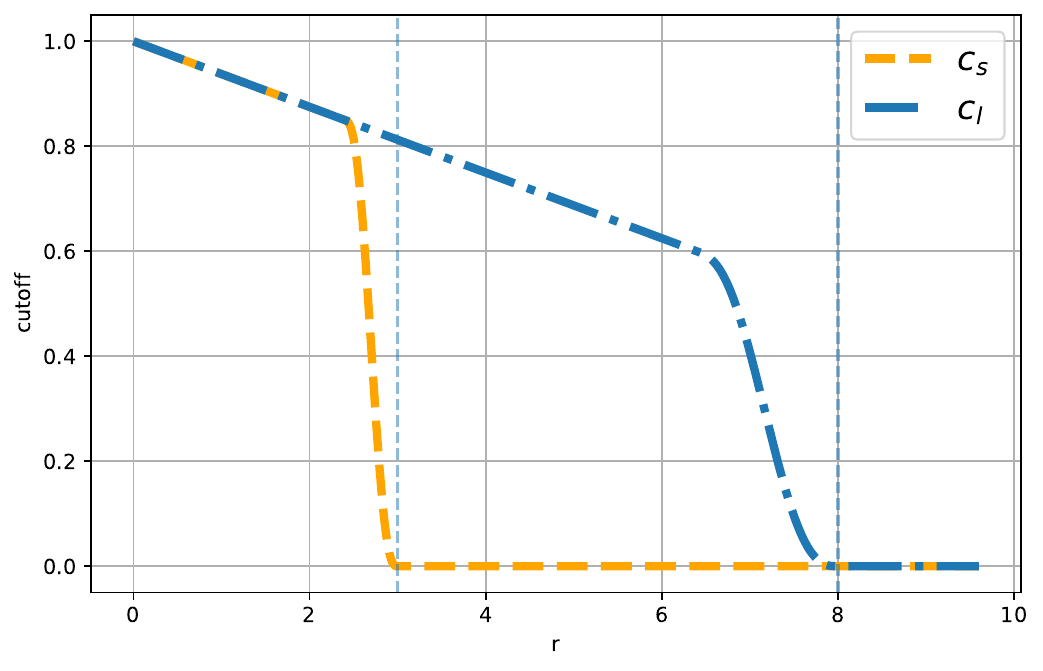}
    \caption{Smoothing functions used in the model, all in $\mathcal{C}^2(\mathbb{R})$. Parameters for illustration: $r_{\mathit{cut}} = 8.0$, $r_{\mathit{short}} = 3.0$, $B = 0.8$ for both $c_s$ and $c_l$.}
    \label{fig:smoothing}
\end{figure}

\subsection{Loss Function}\label{sec:loss_function}

All models are trained in a supervised manner to predict total (system-wise) energies (see \cite{tokita_behler_2023}). The predicted total energy is obtained by summing atom-wise energy contributions,
\[
E^{\mathit{pred}} = \sum\limits_{i=1}^{N_{atoms}} E_i.
\]
The energy loss is normalized by the number of atoms,
\[
L_E = \frac{1}{N_{\mathit{atoms}}}\mathcal{L}_E\left(E^{\mathit{pred}}, E^{true}\right),
\]
where $\mathcal{L}_E$ denotes the chosen energy loss function (either the mean absolute error (MAE) or mean squared error (MSE)). Note that both $E^{\mathit{pred}}$ and $E^{true}$ are scalar values. 
Atomic forces are obtained as the negative gradient of the predicted energy with respect to atomic positions using automatic differentiation,
\[
F_i^{\mathit{pred}} = -\nabla_{r_i}E^{\mathit{pred}}, 
\]
ensuring energy-force consistency and energy conservation by construction. The force loss is averaged over all atoms and Cartesian components:
\[  
L_F = \frac{1}{3\cdot  N_{atoms}} \sum_{i=1}^{N_{atoms}} \sum_{d=1}^{3} \mathcal{L}_F( F_{i,d}^{pred}, F_{i,d}^{true}).
\]
Here, $\mathcal{L}_F$ denotes the force loss function, also chosen as either MAE or MSE. The total loss function used for training is defined as a weighted sum of the energy and force losses:
\begin{align}\label{eq:total_loss}
\mathcal{L} = \lambda_E L_E + \lambda_F L_F,
\end{align}
where $\lambda_E, \lambda_F \in \mathbb{R}_+$ control the relative importance of each contribution. The weights $\lambda_E$ and $\lambda_F$ are treated as hyperparameters that can be adjusted during training to balance the contributions of the energy and force losses.%

\subsection{Architecture Illustration}\label{sec:architecture_fig}

\begin{figure}[H]
    \centering
    \includegraphics[width=0.9\linewidth]{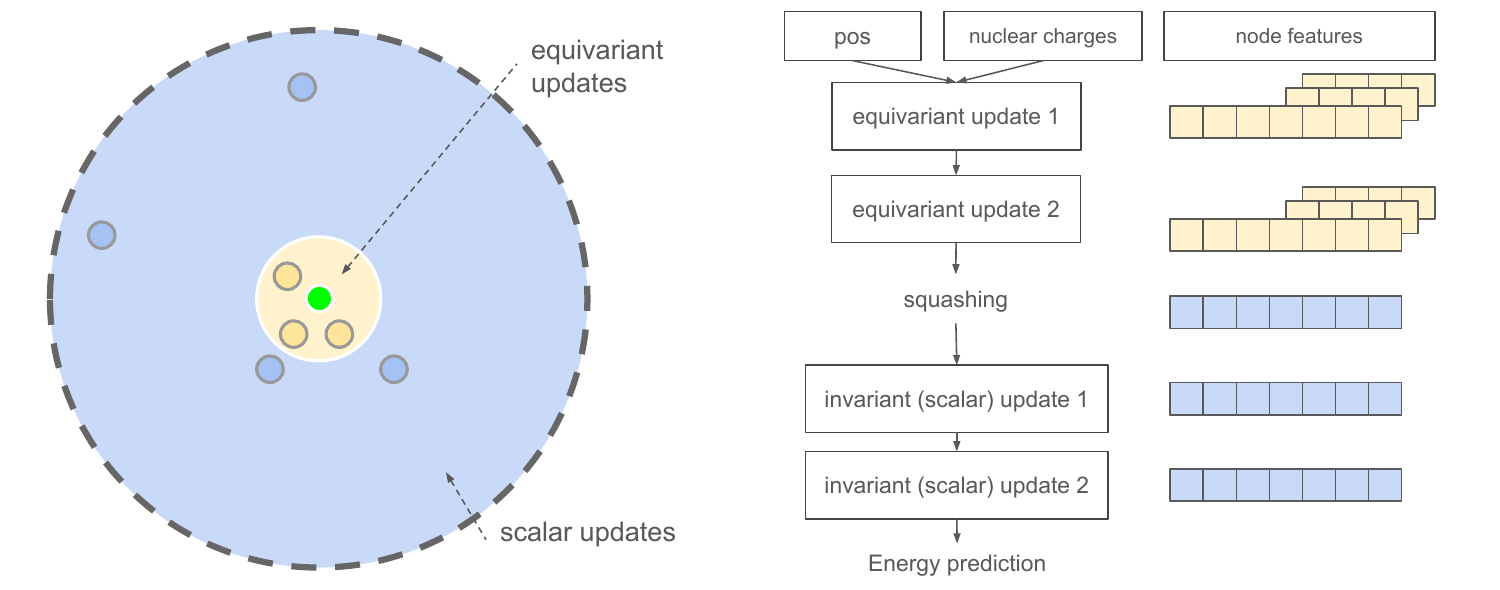}
    \caption{Schematic illustration of the model architecture with two equivariant and two scalar message-passing updates.}
    \label{fig:architecture}
\end{figure}

\subsection{Hyperparameters and Hardware}\label{sec:hyp_param}

All models were trained on NVIDIA GeForce RTX 4090. Training was performed at most for 1000 epochs for all experiments with the MD17 dataset, and at most for 500 epochs for the WPS dataset. We implemented early stopping based on validation loss. The model parameters corresponding to the lowest validation loss are retained. The number of trainable parameters is identical across hybrid configurations with different cutoff radii (348,801), whereas the equivariant- and scalar-only configurations have fewer parameters.
The most important parameters are reported in Table \ref{tab:hyperparams}.

\begin{table}[H]
\begin{center}
\caption{Model parameters were not optimized. We used the same set of hyperparameters across all experiments.}
\label{tab:hyperparams}
\begin{tabular}{@{}l|r@{}}
\toprule
Parameter 	& Value  \\ \midrule
Number of equivariant message passes $N_e$ & 2 \\
Number of scalar message passes $N_s$ & 2 \\
Number of radial distribution functions $G$ & 32 \\
Maximum degree of spherical harmonics $l_{\mathit{max}}$ & 1 \\
Number of scalar features in equivariant block & 32 \\
Number of vector features in equivariant block & 32 \\
Total number of channels & 128 \\
Energy loss function & Mean Squared Error (MSE) \\
Force loss function & Mean Absolute Error (MAE) \\
$(\lambda_E, \lambda_F)$ energy and force weights for the first x\% epochs& [10, 0.1] \\
$(\lambda_E, \lambda_F)$ energy and force weights for the final (1-x)\% epochs& [5, 0.4] \\
Change weights at x\% of the training epochs & 80\% \\
Batchsize & 8\\
Learning rate & 0.001\\
Number of parameters in embedding block & 320 \\
Number of parameters in  equivariant block & 268,288 \\
Number of parameters in scalar block & 12,480 \\
Number of parameters in TP (equivariant to scalar mapping) & 65,536 \\
Number of parameters in readout MLP & 2,177\\
Total number of parameters & 348,801\\
\bottomrule
\end{tabular}
\end{center}
\end{table}

\section{Datasets}
\subsection{WPS Dataset Construction}\label{sec:dataset}

The WPS dataset is derived from the SPICE collection \cite{spiceeastman2023, Eastman_2024}\footnote{see also \hyperlink{https://github.com/openmm/spice-dataset}{https://github.com/openmm/spice-dataset}}, specifically targeting the Solvated PubChem and Water Clusters subsets (see Table \ref{tab:dataset}). After filtering for samples with complete energy and force labels, the final dataset comprises 13,909 configurations. %

\begin{table}[H]
\caption{Dataset -- subset overview.}\label{tab:dataset}
\resizebox{\linewidth}{!}{%
\begin{tabular}{@{}lllll@{}}
\toprule
Subset 	& Number of Molecules / Clusters 	& Number of Conformations 	& Number of Atoms 	& Elements \\\midrule
Solvated PubChem 	&1397 	&13,934 	&63–110 	&H, C, N, O, F, P, S, Cl, Br, I \\
Water Clusters 	& 1 	& 1000 & 	90 & 	H, O\\
\bottomrule
\end{tabular}
}
\end{table}

We further characterized the dataset in terms of atom-type co-occurrence. Table~\ref{tab:pairwise_occurences} reports the number of samples containing at least one atom pair corresponding to the specified row and column atom types. We emphasize that this analysis does not account for interatomic distances. Consequently, although all atom-type combinations are present in the dataset at the sample level, some pairs may lie beyond the interaction cutoff used during training.

\begin{table}[H]
\begin{center}
\caption{Single pairwise occurrence per sample. Each entry in the matrix $O_{ij}$ corresponds to the number of samples in the data set that contain at least one atom of species $i$ and one atom of species $j$.}
\label{tab:pairwise_occurences}
\resizebox{\linewidth}{!}{%
\begin{tabular}{@{}lrrrrrrrrrrrr@{}}
\toprule
   & Atomic number  & H     & C     & N     & O     & F    & P    & S    & Cl   & Br   & I   \\ \midrule
H  & 1                                                   &  \cellcolor[HTML]{EFEFEF}13909 & 12566 & 10168 & 13909 & 2215 & 1042 & 5834 & 2359 & 1157 & 364 \\
C  & 6                                                   & 12566 & \cellcolor[HTML]{EFEFEF}12566 & 10038 & 12566 & 2128 & 899  & 5635 & 2339 & 1117 & 334 \\
N  & 7                                                   & 10168 & 10038 & \cellcolor[HTML]{EFEFEF}10168 & 10168 & 1698 & 599  & 4726 & 1640 & 827  & 236 \\
O  & 8                                                   & 13909 & 12566 & 10168 & \cellcolor[HTML]{EFEFEF}13909 & 2215 & 1042 & 5834 & 2359 & 1157 & 364 \\
F  & 9                                                 & 2215  & 2128  & 1698  & 2215  & \cellcolor[HTML]{EFEFEF}2215 & 147  & 898  & 350  & 160  & 40  \\
P  & 15                                                  & 1042  & 899   & 599   & 1042  & 147  & \cellcolor[HTML]{EFEFEF}\cellcolor[HTML]{EFEFEF}1042 & 389  & 250  & 70   & 5   \\
S  & 16                                                 & 5834  & 5635  & 4726  & 5834  & 898  & 389  & \cellcolor[HTML]{EFEFEF}5834 & 940  & 470  & 97  \\
Cl & 17                                                 & 2359  & 2339  & 1640  & 2359  & 350  & 250  & 940  & \cellcolor[HTML]{EFEFEF}2359 & 150  & 59  \\
Br & 35                                                  & 1157  & 1117  & 827   & 1157  & 160  & 70   & 470  & 150  & \cellcolor[HTML]{EFEFEF}1157 & 7   \\
I  & 53                                                  & 364   & 334   & 236   & 364   & 40   & 5    & 97   & 59   & 7    & \cellcolor[HTML]{EFEFEF}364 \\ \bottomrule
\end{tabular}
}
\end{center}
\end{table}

\subsection{MD17}\label{sec:md17_data}

The MD17 dataset \cite{md17} consists of structures, energies, and forces from ab initio molecular dynamics simulations of eight small organic molecules. All trajectories were generated at 500 K with a 0.5 fs timestep using the PBE+vdW-TS \cite{Perdew1996, Tkatchenko2009} electronic structure method. The datasets range from 150k to nearly 1M conformations per molecule and cover energy ranges of 20–48 kcal / mol and force components of 266–570 kcal / mol / \AA. The task is to predict energies (and forces) using separate models for each molecule. Since each system contains only a single molecule, MD17 probes conformational rather than chemical degrees of freedom.

\section{Additional Results for WPS and MD17}\label{sec:appendix_md17}

\subsection{WPS}\label{sec:wps_dataset}

Table \ref{tab:wps} reports mean values and standard deviations for energy and force MAE across three different data splits of the WPS dataset of equal size.  

\begin{table*}[h]
\centering
\caption{Mean absolute errors for the WPS dataset.  All models were trained on energies and forces. Energy errors are given in [eV/atom], force errors are given in [eV / \AA]. Training times are given in minutes.}\label{tab:wps}
\resizebox{\linewidth}{!}{%
\begin{tabular}{@{}lrrrrrr@{}}
\toprule
equivariant and scalar updates, double cutoff & {[}0.0, 8.0{]} & {[}2.0, 8.0{]} & {[}2.5, 8.0{]} & {[}3.0, 8.0{]} & {[}3.5, 8.0{]} & {[}4.0, 8.0{]} \\ \midrule
Energy MAE Mean                               & 0.017          & 0.016          & 0.015          & 0.015          & 0.015          & 0.015          \\
Energy MAE Std                                & 0.000          & 0.000          & 0.001          & 0.000          & 0.001          & 0.001          \\
Force MAE mean                                & 0.100          & 0.065          & 0.055          & 0.049          & 0.047          & 0.045          \\
Force MAE Std                                 & 0.002          & 0.001          & 0.001          & 0.001          & 0.001          & 0.000          \\
Training time                                 & 121            & 300            & 348            & 425            & 538            & 702            \\ \midrule
equivariant updates only, single cutoff       & NA             & 2.0            & 2.5            & 3.0            & 3.5            & 4.0            \\ \midrule
Energy MAE Mean                               & NA             & 0.013          & 0.012          & 0.014          & 0.014          & 0.014          \\
Energy MAE Std                                & NA             & 0.000          & 0.001          & 0.000          & 0.001          & 0.000          \\
Force MAE mean                                & NA             & 0.134          & 0.090          & 0.072          & 0.061          & 0.055          \\
Force MAE Std                                 & NA             & 0.000          & 0.000          & 0.001          & 0.001          & 0.001          \\
Training time                                 & NA             & 237            & 296            & 378            & 485            & 618            \\ \bottomrule
\end{tabular}
}
\end{table*}

\subsection{MD17}\label{sec:md17_results}

The results reported in Table \ref{tab:md17} correspond to the mean MAE over the three data splits. Table  \ref{tab:md17} also includes results for  SchNet and DimeNet, as reported in \cite{gasteiger2022dimenet} as well as PaiNN and PhysNet, as reported in \cite{painn2021}, MACE as reported in \cite{mace_architecture_2023} and Equiformer as reported in \cite{yi_lun_equiformer_2022}. Note that MACE was trained on the revised MD17 dataset (rMD17 \cite{christensen2020rolegradientsmachinelearning}).

As we did not use the same data samples for the MD17 benchmark analysis as those reported in the literature, we constructed three independent datasets of equal size by randomly sampling 1,250 configurations per solute. Each dataset was split into 1,000, 125, and 125 samples for training, validation, and testing, respectively. Table \ref{tab:md17_std} reports the mean and standard deviation of the MAE loss obtained by training the models independently on each of the three dataset variants.

\begin{table}[h]
\caption{Mean absolute errors for the MD17 dataset. For each solute, \texttt{PEANUT} was trained and evaluated using three independent random splits, each comprising 1000 training, 125 validation, and 125 test configurations. \texttt{PEANUT} errors are reported as means over the three splits. Energy errors refer to total molecular energies and are given in [kcal/mol], while force errors are averaged over Cartesian force components and given in [kcal/mol/\AA]. NA denotes unavailable data in the respective primary source. Published results for other MLIPs are included for context. In particular, MACE was evaluated on the revised MD17 dataset (rMD17 \cite{christensen2020rolegradientsmachinelearning}), whereas the other reference results were obtained using the original MD17 dataset. Note that different data splits were used, and comparisons between models should therefore be made with caution.}
\label{tab:md17}
\resizebox{\linewidth}{!}{%
\begin{tabular}{@{}ll|rrrrr|r||rrrr@{}}
\toprule
solute         & type   & \multicolumn{1}{l}{SchNet} & \multicolumn{1}{l}{DimeNet} & \multicolumn{1}{l}{PaiNN} & \multicolumn{1}{l}{PhysNet} & \multicolumn{1}{l}{Equiformer ($L_{\mathit{max}} = 3$)} & \multicolumn{1}{l}{MACE} & \multicolumn{1}{l}{{[}0.0,  8.0{]}} & \multicolumn{1}{l}{{[}2.0,  8.0{]}} & \multicolumn{1}{l}{{[}2.5,  8.0{]}} & \multicolumn{1}{l}{{[}3.0,  8.0{]}} \\ \midrule
\multirow{2}{*}{Aspirin}        & energy & 0.37                       & 0.20                        & 0.159                     & 0.230                       & 0.122                                                   & 0.051                    & 0.676                               & 0.372                               & 0.350                               & 0.323                               \\
                                & force  & 1.35                       & 0.50                        & 0.371                     & 0.605                       & 0.152                                                   & 0.152                    & 1.453                               & 0.789                               & 0.717                               & 0.702                               \\
\multirow{2}{*}{Benzene}        & energy & 0.08                       & 0.08                        & NA                        & NA                          & 0.058                                                   & 0.009                    & 0.093                               & 0.071                               & 0.069                               & 0.070                               \\
                                & force  & 0.31                       & 0.19                        & NA                        & NA                          & 0.187                                                   & 0.007                    & 0.514                               & 0.213                               & 0.191                               & 0.211                               \\
\multirow{2}{*}{Ethanol}        & energy & 0.08                       & 0.06                        & 0.063                     & 0.059                       & 0.051                                                   & 0.009                    & 0.190                               & 0.099                               & 0.101                               & 0.079                               \\
                                & force  & 0.39                       & 0.23                        & 0.230                     & 0.160                       & 0.067                                                   & 0.048                    & 0.726                               & 0.397                               & 0.416                               & 0.316                               \\
\multirow{2}{*}{Malonaldehyde}  & energy & 0.13                       & 0.10                        & 0.091                     & 0.094                       & 0.074                                                   & 0.018                    & 0.424                               & 0.232                               & 0.179                               & 0.155                               \\
                                & force  & 0.66                       & 0.38                        & 0.319                     & 0.319                       & 0.125                                                   & 0.095                    & 1.232                               & 0.730                               & 0.570                               & 0.521                               \\
\multirow{2}{*}{Naphthalene}    & energy & 0.16                       & 0.12                        & 0.117                     & 0.142                       & 0.101                                                   & 0.012                    & 0.344                               & 0.182                               & 0.175                               & 0.146                               \\
                                & force  & 0.58                       & 0.22                        & 0.083                     & 0.310                       & 0.046                                                   & 0.037                    & 0.968                               & 0.441                               & 0.419                               & 0.346                               \\
\multirow{2}{*}{Salicylic acid} & energy & 0.20                       & 0.13                        & 0.114                     & 0.126                       & 0.099                                                   & 0.021                    & 0.353                               & 0.236                               & 0.199                               & 0.170                               \\
                                & force  & 0.85                       & 0.37                        & 0.209                     & 0.337                       & 0.090                                                   & 0.071                    & 1.143                               & 0.668                               & 0.592                               & 0.541                               \\
\multirow{2}{*}{Toluene}        & energy & 0.12                       & 0.10                        & 0.097                     & 0.100                       & 0.085                                                   & 0.012                    & 0.296                               & 0.137                               & 0.125                               & 0.126                               \\
                                & force  & 0.57                       & 0.22                        & 0.102                     & 0.191                       & 0.048                                                   & 0.035                    & 0.969                               & 0.391                               & 0.380                               & 0.377                               \\
\multirow{2}{*}{Uracil}         & energy & 0.14                       & 0.12                        & 0.104                     & 0.108                       & 0.099                                                   & 0.012                    & 0.434                               & 0.142                               & 0.143                               & 0.132                               \\
                                & force  & 0.56                       & 0.30                        & 0.140                     & 0.218                       & 0.078                                                   & 0.048                    & 1.467                               & 0.436                               & 0.396                               & 0.357                              
    \\ \bottomrule                        
\end{tabular}
}
\end{table}

\begin{table}[h]
\begin{center}
\caption{Mean and standard deviation computed from all three independent dataset variants of the MD17 dataset. All splits contain 1000 training, 125 validation and 125 test samples.}
\label{tab:md17_std}
\begin{tabular}{@{}ll|rr|rr|rr|rr@{}}
\toprule
                                &        & \multicolumn{2}{c}{{[}0.0, 8.0{]}} & \multicolumn{2}{c}{{[}2.0, 8.0{]}} & \multicolumn{2}{c}{{[}2.5, 8.0{]}} & \multicolumn{2}{c}{{[}3.0, 8.0{]}} \\ \midrule
solute                          & type   & Mean         & Std         & Mean         & Std         & Mean         & Std         & Mean         & Std         \\ \midrule
\multirow{2}{*}{Aspirin}        & energy & 0.676                    & 0.035                   & 0.372                    & 0.025                   & 0.350                    & 0.024                   & 0.323                    & 0.039                   \\
                                & force  & 1.453                    & 0.046                   & 0.789                    & 0.020                   & 0.717                    & 0.030                   & 0.702                    & 0.014                   \\
\multirow{2}{*}{Benzene}        & energy & 0.093                    & 0.007                   & 0.071                    & 0.003                   & 0.069                    & 0.005                   & 0.070                    & 0.005                   \\
                                & force  & 0.514                    & 0.044                   & 0.213                    & 0.005                   & 0.191                    & 0.013                   & 0.211                    & 0.007                   \\
\multirow{2}{*}{Ethanol}        & energy & 0.190                    & 0.048                   & 0.099                    & 0.026                   & 0.101                    & 0.013                   & 0.079                    & 0.004                   \\
                                & force  & 0.726                    & 0.095                   & 0.397                    & 0.048                   & 0.416                    & 0.025                   & 0.316                    & 0.017                   \\
\multirow{2}{*}{Malonaldehyde}  & energy & 0.424                    & 0.056                   & 0.232                    & 0.036                   & 0.179                    & 0.030                   & 0.155                    & 0.005                   \\
                                & force  & 1.232                    & 0.100                   & 0.730                    & 0.068                   & 0.570                    & 0.053                   & 0.521                    & 0.013                   \\
\multirow{2}{*}{Naphthalene}    & energy & 0.344                    & 0.038                   & 0.182                    & 0.010                   & 0.175                    & 0.012                   & 0.146                    & 0.003                   \\
                                & force  & 0.968                    & 0.096                   & 0.441                    & 0.019                   & 0.419                    & 0.019                   & 0.346                    & 0.013                   \\
\multirow{2}{*}{Salicylic acid} & energy & 0.353                    & 0.016                   & 0.236                    & 0.013                   & 0.199                    & 0.008                   & 0.170                    & 0.010                   \\
                                & force  & 1.143                    & 0.011                   & 0.668                    & 0.014                   & 0.592                    & 0.015                   & 0.541                    & 0.020                   \\
\multirow{2}{*}{Toluene}        & energy & 0.296                    & 0.038                   & 0.137                    & 0.027                   & 0.125                    & 0.013                   & 0.126                    & 0.012                   \\
                                & force  & 0.969                    & 0.046                   & 0.391                    & 0.038                   & 0.380                    & 0.027                   & 0.377                    & 0.017                   \\
\multirow{2}{*}{Uracil}         & energy & 0.434                    & 0.017                   & 0.142                    & 0.006                   & 0.143                    & 0.006                   & 0.132                    & 0.007                   \\
                                & force  & 1.467                    & 0.078                   & 0.436                    & 0.027                   & 0.396                    & 0.032                   & 0.357                    & 0.029                  
\\ \bottomrule
\end{tabular}
\end{center}
\end{table}

\end{document}